\documentclass[conference]{IEEEtran}
\usepackage{times}

\usepackage[numbers]{natbib}
\usepackage{multicol}
\usepackage[bookmarks=true]{hyperref}
\usepackage{amsmath}

\usepackage{amssymb}
 \usepackage{graphicx} 
\usepackage{cuted}
\usepackage{capt-of}
\usepackage{todonotes}
\hypersetup{hidelinks}

\usepackage{xcolor}
\definecolor{cdyn}{HTML}{3B7A2A}%
\definecolor{cinv}{HTML}{B8611A}%
\definecolor{cfwd}{HTML}{4259A3}%
\definecolor{cidm}{HTML}{C9463B}%
\DeclareRobustCommand{\Ldyn}{\textcolor{cfwd}{$\mathcal{L}_{\mathrm{dyn}}$}}
\DeclareRobustCommand{\Lidm}{\textcolor{cidm}{$\mathcal{L}_{\mathrm{idm}}$}}
\DeclareRobustCommand{\Lvic}{\textcolor{cinv}{$\mathcal{L}_{\mathrm{vic}}$}}
\DeclareRobustCommand{\Lsep}{\textcolor{cinv}{$\mathcal{L}_{\mathrm{sep}}$}}

\begin{document}

\title{Learning First-Order Symbolic Visual World Models for Multi-Skill Robot Manipulation}

\author{\authorblockN{Abhiroop Ajith and Constantinos Chamzas}
\authorblockA{Department of Robotics Engineering\\
Worcester Polytechnic Institute\\
Worcester, MA, USA\\
Email: \{aajith, cchamzas\}@wpi.edu}}

\maketitle

\begin{strip}
    \centering
    \includegraphics[width=\textwidth]
        {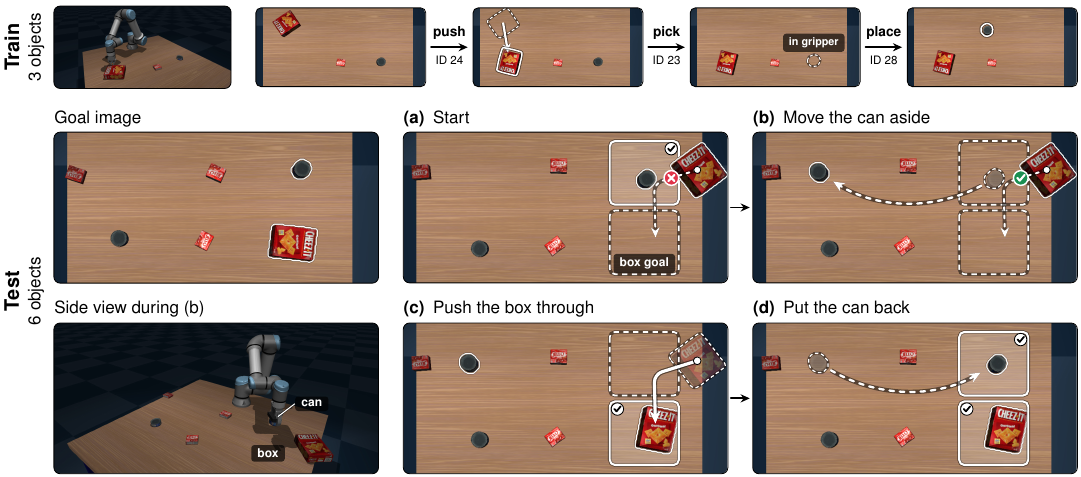}
    \captionof{figure}{%
        \textbf{Generalizing multi-skill visual planning from 3 to 6 objects.}
\emph{Top:} During training, the robot collects random RGB-D transitions
with 3 objects using opaque skill IDs (e.g., push, pick, place).
\emph{Bottom:} At test time, the learned first-order world model plans
directly from start and goal images in an unseen 6-object \emph{Pocket Trap}
layout: (a)~the ungraspable cracker box is blocked by a can already at its
goal; (b)~the robot temporarily moves the can aside, (c)~pushes the box to
its goal, and (d)~returns the can.}
\label{fig:intro}
\end{strip}

\begin{abstract}
First-order symbolic world models enable robots to plan over long
horizons and generalize to scenes with more objects, but existing methods
typically assume predefined object states or skills with explicit object
arguments. We present a framework that learns first-order STRIPS world
models directly from RGB-D transitions and opaque skill IDs, without
ground-truth object masks, poses, or skill-to-object bindings. From
interaction data, our method discovers object masks, encodes
each object into discrete codes that separate what changes under a skill
from what stays fixed, and uses CP-SAT to learn object predicates,
lifted operators, and the conditions identifying which object each skill
affects. In preliminary MuJoCo experiments with 34 prehensile and
non-prehensile skills, models trained only on 3-object scenes generalize zero-shot to 66 unseen 4--6 object tasks directly from start and goal images, including non-monotonic pick-and-push rearrangements. Across three seeds, our framework finds valid plans for 99.0\%(196/198) of
tasks and achieves 87.4\% (173/198) open-loop execution success.
\end{abstract}

\IEEEpeerreviewmaketitle

\section{Introduction}

Humans reason about manipulation tasks at different levels of abstraction. When packing a lunch, we reason about which objects need to be placed in a bag and in what order, abstracting away irrelevant details such as the color of the bag. Endowing robots with similar capabilities would allow them to reason by composing existing skills~\cite{konidaris_skills_2018,silver2023,kumar2023}. We study how robots can autonomously acquire such representations from visual observations and interactions.

The structure of an abstract representation determines its reasoning and generalization capabilities. A monolithic representation~\cite{ajith2026learningdiscreteabstractionsvisual} encodes each scene as a single symbol, while a propositional representation~\cite{asai2022latplan,konidaris_skills_2018} factorizes it into Boolean facts. First-order representations define predicates over objects and operators over object variables~\cite{bonet2020structure,rodriguez2021}, allowing the same operator to describe skill effects across different objects.

However, learning first-order models in robotic manipulation typically assumes an existing object-centric representation~\cite{james2022,ahmetoglu2022,ahmetoglu2024} or skills with explicit object arguments~\cite{silver2023,kumar2023,liang2025visualpredicator}. Learning these representations directly from visual interactions, without predefined objects or skill-to-object bindings, remains an open challenge.

We hypothesize that first-order symbolic world models can be learned directly from visual observations and skill executions.
We propose a framework that uses RGB-D observations and high-level skills identified only by their IDs.
It discovers objects, learns discrete representations that separate skill-dependent properties from invariant ones, and uses constraint optimization to jointly discover predicates, lifted skill operators, and their target-binding conditions.
The resulting model enables planning directly between start and goal images.~\autoref{fig:intro} illustrates this capability: trained on three-object scenes, the robot plans a sequence of picks and pushes in an unseen six-object scene, temporarily moving an object from its goal to make room for another.

We evaluate our framework on manipulation tasks requiring the composition of prehensile and non-prehensile skills. Trained exclusively on three-object scenes, our method finds plans for 196 of 198 task instances with up to six objects across three seeds, and successfully executes 173 in simulation. These results provide preliminary evidence that the learned representations generalize to scenes with more objects than those encountered during training.

\section{Related Work}
\label{sec:related_work}

\paragraph{Learning lifted symbolic models.}
First-order predicates and operator schemas can be recovered directly
from transition-graph structure without symbolic state
labels~\cite{bonet2020structure,rodriguez2021}, and even when the
object affected by each action is left implicit in symbolic
traces~\cite{jansen2025synth}. Extending lifted model learning to
images, however, still relies on extra supervision or preprocessing:
existing visual methods assume pre-extracted object crops or
features~\cite{asai2019fosae}, or known object sets, predicate
signatures, and symbolic labels at trace
boundaries~\cite{xgt:24,xgt:26}.

\paragraph{Learning symbols for manipulation skills.}
Methods that learn planning abstractions for manipulation typically
assume either pre-segmented objects or skills that take explicit object
arguments. James et al.~\cite{james2022} assume factored object states,
while DeepSym and Relational DeepSym~\cite{ahmetoglu2022,ahmetoglu2024}
learn manipulation rules from object crops or per-object features with
the involved objects specified. Bilevel
planning~\cite{silver2023,kumar2023} and recent VLM-based
approaches~\cite{liang2025visualpredicator,athalye2026pix2pred,yang2026skillwrapper}
invent or ground predicates from visual observations, but still rely on
object-parameterized skills. In contrast, we are given neither objects
nor skill arguments: from raw RGB-D transitions labeled only with opaque
skill IDs, our framework learns object representations, predicates,
lifted operators, and which object each skill affects.

\begin{figure*}[t]
    \centering
    \includegraphics[width=0.95\textwidth]{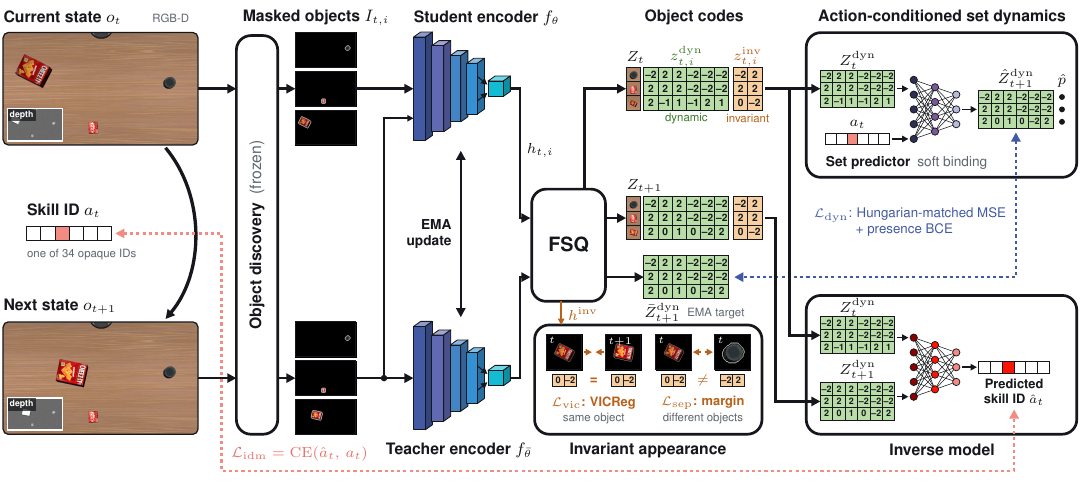}
    \vspace{-0.5em}
    \caption{\textbf{Training the object encoder.} Each discovered object mask
$M_{t,i}$ is encoded into a discrete FSQ code with a \textcolor{cdyn}{dynamic}
part $z_{t,i}^{\mathrm{dyn}}$ and an \textcolor{cinv}{invariant} part
$z_{t,i}^{\mathrm{inv}}$. A \textcolor{cfwd}{forward set-dynamics model}
(\Ldyn) and an \textcolor{cidm}{inverse skill-prediction model} (\Lidm) train
the dynamic branch against an EMA teacher encoder, while
\textcolor{cinv}{VICReg alignment} (\Lvic) across moved views and a
\textcolor{cinv}{within-frame margin loss} (\Lsep) train the invariant branch.}
    \label{fig:encoder}
\end{figure*}

\section{Abstraction Levels for Planning}
\label{sec:abstraction_levels}

Planning requires representations of states and actions. Lower levels
preserve physical details and require complex transition models to
predict action effects, whereas higher levels simplify the transition
model and support generalization across scenes, but often rely on
manually engineered representations and domain-specific assumptions.
Learning abstractions aims to discover these representations from
lower-level data, reducing manual
engineering~\cite{konidaris_skills_2018}. Below, we describe six levels
of abstraction, building from continuous interactions to first-order
symbolic representations.

\noindent\textbf{Level 0: Raw Visuomotor Representation.}
At the lowest level, the state combines the visual observation and robot
joint state, $x_t=(o_t,q_t)$ with $o_t\in\mathcal{O}$, and the control
$u_t\in\mathcal{U}$ specifies joint commands. The system evolves via an
unknown low-level transition function $x_{t+1}=f(x_t,u_t)$,
$f:\mathcal{X}\times\mathcal{U}\rightarrow\mathcal{X}$, which is
challenging to learn from data and difficult to generalize outside its
training distribution.

\noindent\textbf{Level 1: Visuomotor Skills.}
This level abstracts the action space by grouping sequences of low-level
controls into reusable skills. Each skill $i$ is a controller $\pi_i$
parameterized by a continuous vector $\theta\in\Theta_i$ (e.g.,
$\texttt{Pick}(x,y)$, $\texttt{Place}(x,y)$,
$\texttt{Push}(x_1,y_1,x_2,y_2)$) that generates commands
$u_{t+k}=\pi_i(x_{t+k};\theta)$ for $k=0,\ldots,\tau_i-1$ until
termination time $\tau_i$. Because the controller handles joint states
internally, each skill induces a temporally extended transition over
workspace observations, allowing the planner to operate directly over
$o_t$.

\noindent\textbf{Level 2: Discrete Visuomotor Skills.}
Discretizing each skill's continuous parameter space into a finite set of
regions produces a finite library $\mathcal{A}$ of discrete skills, e.g.,
$\texttt{Place}(x,y)\rightarrow\{\texttt{Place}_{r_1},\texttt{Place}_{r_2},\ldots\}$.
Each action $a\in\mathcal{A}$ specifies where a skill operates, but does
not necessarily identify which object it affects (e.g.,
$\texttt{Place}_{r_1}$ places the currently held object into region $r_1$). 

\noindent\textbf{Level 3: Monolithic Task-State Representation.}
Given $\mathcal{A}$, workspace observations are abstracted into discrete
task-level states $s_t=\phi(o_t)$ with transitions
$s_{t+1}=T(s_t,a_t)$, mapping observations to the same state when they
satisfy the same task goals, admit the same applicable skills, and
produce equivalent abstract outcomes. Planning then amounts to searching
this directed state graph, where edges are labeled by skill IDs. Because
each node represents an entire scene configuration, however,
generalization to scenes with different object sets is limited.

\noindent\textbf{Level 4: Propositional STRIPS.}
This level factorizes each monolithic state into a set of Boolean
propositions $s=\{p_1,\ldots,p_m\}$, where each $p_i$ represents a binary
property of the scene. Actions are represented as grounded propositional
STRIPS operators~\cite{fikes1971strips},
$\omega_a=(\operatorname{Pre}(\omega_a),\operatorname{Add}(\omega_a),\operatorname{Del}(\omega_a))$,
producing the successor state
$s'=(s\setminus\operatorname{Del}(\omega_a))\cup\operatorname{Add}(\omega_a)$.
Although facts can change independently, the propositions and operators
remain specific to the learned planning domain without explicitly
capturing reusable structure across objects.

\noindent\textbf{Level 5: First-Order STRIPS.}
The final level introduces object variables $x$, replacing independent
propositions with predicates $p_1(x),\ldots,p_m(x)$ and grounded
operators with lifted schemas
$\omega_a(x)=(\operatorname{Pre}_{\omega_a}(x),\operatorname{Add}_{\omega_a}(x),\operatorname{Del}_{\omega_a}(x))$.
Assigning a specific object to $x$ produces a grounded operator instance,
allowing the same schema to describe a skill's effects across different
objects and supporting generalization to scenes with different numbers
and configurations of objects.

\section{Problem Formulation}
\label{sec:problem}
We consider a robot operating at Level~2 of the abstraction hierarchy, with a
predefined library of discrete visuomotor skills $\mathcal A$ and RGB-D
observations $o_t\in\mathcal O$. We assume that each skill induces a
well-defined task-level transition and modifies at most one object in the
scene. However, neither the objects nor the object affected by each skill are
provided. The robot collects a dataset of skill executions
\begin{equation}
\mathcal D=\{(o_t,a_t,o_{t+1})\}_{t=1}^{T},\qquad a_t\in\mathcal A.
\end{equation}
Our objective is to learn a first-order STRIPS-style world model
(Level~5): a discrete state representation, object-level predicates, lifted
skill operators, and rules that identify the object affected by each skill.

\section{Methodology}
We recover the Level~5 model from Level~2
transitions in three stages, each supplying one piece that the raw
interactions leave implicit: the objects in the scene, each object's
changing and invariant properties, and the symbolic rules governing when
and to which object each skill applies.
First, \textbf{object discovery} (\autoref{sec:object_discovery}) segments
the objects in each image, producing a set of masks
$\{M_{t,1},\ldots,M_{t,n_t}\}$.
Second, \textbf{discrete object encoding} (\autoref{sec:object_codes})
assigns each masked object a discrete code
$z_{t,i}=(z_{t,i}^{\mathrm{dyn}}, z_{t,i}^{\mathrm{inv}})$ separating
properties affected by skills from those that remain fixed, converting the
image dataset into discrete object transitions
$\mathcal{D}_Z = \{(Z_t, a_t, Z_{t+1})\}$.
Finally, \textbf{symbolic model learning} (\autoref{sec:symbolic}) uses
CP-SAT to induce object predicates, target-binding rules, and lifted
STRIPS operators from $\mathcal{D}_Z$, which we use to plan directly
between start and goal images.

\subsection{Object Discovery}
\label{sec:object_discovery}
We first learn to find individual objects directly from the raw RGB-D
images, without ground-truth masks or object positions. Since the camera is fixed, the background stays the same across frames
while the objects move. We use this to learn which pixels belong to
the background and which belong to objects.

Next, we group the object pixels into separate regions—one per
object—using their color, depth, and pretrained DINOv2
features~\cite{oquab2024dinov2learningrobustvisual}. To keep each
object intact and separate, training favors using as few regions as
needed (so one object is not split into pieces) and penalizes grouping
pixels across background gaps (so separated objects are not merged).
After training, we freeze this module (\autoref{fig:encoder}, left); each active region produces a
mask, giving an unordered set of visible object masks
$\{M_{t,1},\ldots,M_{t,n_t}\}$ for every frame.

\subsection{Learning Discrete Object-Level Representations}
\label{sec:object_codes}

We next encode each discovered object into a discrete code $z_{t,i}$,
representing the scene as an unordered multiset
$Z_t=\{\!\{z_{t,i}\}\!\}_{i=1}^{n_t}$. Each code has two parts (\autoref{fig:encoder}): a
\textcolor{cdyn}{\emph{dynamic}} part $z_{t,i}^{\mathrm{dyn}}$ that captures what changes
when a skill executes, and an \textcolor{cinv}{\emph{invariant}} part $z_{t,i}^{\mathrm{inv}}$
that captures what stays the same. For example,
the same pick and place skills can be executed on a can or a gelatin
box. A code trained only on skill effects can assign them the same
representation, even though a goal image may require the can—not the
box—at a specific location.

To preserve both position and appearance, we keep each object inside
the full image frame and mask out all other pixels. A shared
convolutional encoder $f_\theta$ with Finite Scalar Quantization
(FSQ)~\cite{mentzer2024finite} maps each masked region to a discrete code:
\begin{equation}
\begin{aligned}
I_{t,i}
  &= \operatorname{concat}
     \bigl(o_t^{\mathrm{RGB}}\odot M_{t,i},M_{t,i}\bigr),\\
z_{t,i}
  &= Q\bigl(f_\theta(I_{t,i})\bigr)
  = \bigl(z_{t,i}^{\mathrm{dyn}},z_{t,i}^{\mathrm{inv}}\bigr)
  \in \mathcal C_{\mathrm{dyn}}\times\mathcal C_{\mathrm{inv}}.
\end{aligned}
\label{eq:object_codes}
\end{equation}

\paragraph{Dynamic codes.}
We train the dynamic part to predict how the scene changes after a
skill is executed. Given the current dynamic codes $Z_t^{\mathrm{dyn}}$
and the skill ID $a_t$, a \textcolor{cfwd}{forward model} (\Ldyn) predicts which single object is
affected and how its code or visibility changes, while also allowing a
held object to reappear. Because the masks have no fixed ordering
across frames, we match predicted and observed codes as unordered sets
against a slowly updated teacher encoder (EMA). To prevent trivial
constant codes, an \textcolor{cidm}{inverse model} (\Lidm) also predicts $a_t$ from the
before-and-after codes, forcing them to preserve the distinctions
needed to identify each skill.

\paragraph{Invariant codes.}
We train the invariant part to stay consistent for the same object
across different locations. Because each skill moves at most one
object, matching stationary masks between consecutive frames leaves the
single moved object as a positive pair; similarly, an object that
disappears when picked is paired with the next object that reappears
when placed. We pull these paired views together using
\textcolor{cinv}{VICReg}~\cite{bardes2022vicreg} (\Lvic) to prevent collapse, and push different
objects in the same frame apart with a \textcolor{cinv}{margin loss} (\Lsep), using the training assumption that
each object type appears at most once per scene. At test time,
identical copies can share an invariant code while remaining
separate entries in $Z_t$.

Both branches are trained jointly with a commitment penalty that keeps
embeddings close to the discrete FSQ grid. After training, we freeze
the encoder, discard the forward and inverse heads, and encode the
dataset into discrete object transitions
$\mathcal D_Z=\{(Z_t,a_t,Z_{t+1})\}$.

\subsection{Learning Lifted Predicates and Operators with CP-SAT}
\label{sec:symbolic}

Finally, we learn a lifted symbolic world model from the discrete object
transitions $\mathcal D_Z$ using CP-SAT. Because predicates and
operators are defined over object variables rather than specific scenes,
the learned model can be applied directly to scenes with more objects.

\paragraph{Object predicates and symbolic states.}
Some object properties change when skills are executed (such as whether
an object is held), while others stay fixed (such as its width). We
capture these with fluent predicates mapped from dynamic codes and
static predicates mapped from invariant codes (names such as \emph{held}
are used only for clarity; the learned predicates are unnamed). For a
visible object $x$ with code $(c_x, d_x)$, CP-SAT learns two binary tables
shared across all objects:
\begin{equation}
p(x)=U_{c_x,p},\qquad q(x)=K_{d_x,q},
\label{eq:shared_grounding}
\end{equation}
where $p$ is fluent and $q$ is static. Temporarily invisible objects remain in the symbolic state, preserving invariant codes and static predicates; during induction, their fluent values are constrained by the executed operators’ effects until they reappear. Collecting an object's predicate
values into a vector $v_x$, we represent a scene with objects $O$ as the
multiset $S=\{\!\{(v_x,d_x)\}\!\}_{x\in O}$. Keeping $d_x$ alongside
$v_x$ lets the goal test tell apart visually different objects that
satisfy the same predicates.

\paragraph{Target binding and shared schemas.}
An opaque skill ID specifies which controller to execute, not which
object it affects. Following~\cite{jansen2025synth}, we learn a
\emph{target predicate} $p_a\in\mathcal P$ for each skill ID $a$ to
identify the unique object $x$ it acts on—for example, a placing skill
can select the object satisfying $\mathit{held}(x)$. The skill is
applicable to $x$ when $x$ is the only object satisfying $p_a$ and the
remaining preconditions $G_a$ hold:
\begin{equation}
\begin{aligned}
\operatorname{App}_a(S,x)\iff{}&p_a(x)\land G_a(x,S)\\
&{}\land\bigl(\forall y\in O\setminus\{x\}:\neg p_a(y)\bigr).
\end{aligned}
\label{eq:app}
\end{equation}
Here $G_a$ checks predicates on $x$, and can require a predicate to be
false for every other object (such as requiring no other object to be
held before picking). When executed, the operator updates only $x$'s
fluent predicates via STRIPS add and delete effects; all static
predicates, other objects, and invariant codes stay unchanged.

Different skill IDs often perform the same type of manipulation at
different locations—for instance, several picking skills select targets
at different locations while sharing the same $\mathit{held}(x)$ effect.
Rather than learning every ID independently, the solver groups skills
into reusable schemas that share preconditions and effects, letting
individual IDs differ only where needed.

\paragraph{Learning from transitions.}
Matching unchanged object codes before and after each skill execution
identifies the affected object $x_e$. We then formulate model learning
as a constraint problem~\cite{bonet2020structure,ajith2026stripswm} with
three requirements:
\begin{enumerate}
    \item \textbf{Observed applicability.} The executed skill $a_e$ must
    apply to the affected object: $\operatorname{App}_{a_e}(S_e,x_e)$.

    \item \textbf{Successor agreement.} Applying the operator's effects
    to $S_e$ must reproduce the observed next state $S'_e$.

    \item \textbf{Missing skills.} A skill ID never executed from a
    visited state $S$ provides evidence that it is inapplicable there:
    $\nexists x\in O:\operatorname{App}_a(S,x)$. This constrains
    preconditions that observed executions alone leave open.
\end{enumerate}
Because observations can be noisy and an applicable skill may simply
never have been tried, we treat these three requirements as soft
constraints rather than hard rules.

\paragraph{Two-step fitting.}
We solve this optimization in two steps. First, CP-SAT learns the
predicate tables $(U,K)$ along with an independent operator for each
skill ID. Second, we freeze $(U,K)$, merge visited states that map to
the same symbolic state, and refit the shared schemas. Merging
equivalent states prevents a skill observed under one noisy visual
encoding from being counted as missing under another. The solver
minimizes a weighted sum of transition errors and allowed missing
skills—with weights set automatically from the observed error rate and
state visit counts—and breaks ties toward simpler models with fewer
schemas and preconditions.

\paragraph{Planning.}
At test time, we convert the start and goal images into symbolic states
using the trained encoder and learned tables $(U,K)$. We then use
breadth-first search (BFS) to find the shortest sequence of executable
skills from the start state to the goal.

\section{Preliminary Experiments and Results}
\label{sec:results}

\paragraph{Domain and training setup.}
We evaluate our framework in a MuJoCo digital twin of a UR16e arm with a
parallel-jaw gripper observed by a fixed overhead RGB-D camera with
realistic depth noise. The robot has $34$ opaque skills covering picking,
placing, and pushing across the workspace. Scenes contain graspable YCB
objects (tuna cans and gelatin boxes) alongside a wide cracker box that
exceeds the gripper's opening width and can only be pushed.

We collect $160$ training episodes ($4{,}592$ transitions, including
${\sim}1.5\%$ unfiltered physical failures) by executing random applicable
skills on scenes with $N{=}3$ distinct objects, and hold out $20$
episodes ($536$ transitions) to evaluate next-state prediction. All
results below are reported across three random seeds.

\paragraph{Evaluation tasks.}
To test whether a model trained on $3$-object scenes generalizes to
larger, more complex scenes, we evaluate $66$ layouts containing $4$--$6$
objects across five task families:
\begin{itemize}
    \item \emph{Free} ($6$ tasks, $4$--$5$ objects): objects move
    independently to empty spots.
    \item \emph{Blocked} ($6$ tasks, $4$--$5$ objects): one object must
    clear a spot before another can move into it.
    \item \emph{Swap} ($6$ tasks, $4$--$5$ objects): two graspable objects
    trade locations via an empty spot.
    \item \emph{Affordance Swap} ($24$ tasks, $4$--$6$ objects): the
    ungraspable cracker box trades places with a graspable object,
    combining picking, placing, and pushing.
    \item \emph{Pocket Trap} ($24$ tasks, $4$--$6$ objects): the cracker
    box's only push exit is blocked by a graspable object already at its
    goal, requiring the robot to move the blocker aside, push the box out,
    and put the blocker back.
\end{itemize}

\begin{table}[t]
\centering
\caption{Three-seed planning and open-loop MuJoCo execution across $66$
unseen $4$--$6$ object tasks.}
\label{tab:e2e_results}
\setlength{\tabcolsep}{3.8pt}
\begin{tabular}{lccccc}
\hline
 & & \multicolumn{3}{c}{Valid Plans (Learned Model)} & Open-Loop \\
\cline{3-5}
Task Suite & Objs & Greedy & Monotonic & Full & Sim SR \\
\hline
Free            & 4--5 & 18/18  & 18/18   & \textbf{18/18}   & 18/18 (100\%)  \\
Blocked         & 4--5 & 12/18  & 18/18   & \textbf{18/18}   & 18/18 (100\%)  \\
Swap            & 4--5 & 0/18   & 18/18   & \textbf{18/18}   & 14/18 (77.8\%) \\
Affordance Swap & 4--6 & 0/72   & 70/72   & \textbf{70/72}   & 58/72 (80.6\%) \\
Pocket Trap     & 4--6 & 0/72   & 0/72    & \textbf{72/72}   & 65/72 (90.3\%) \\
\hline
\textbf{Total}  & \textbf{4--6} & \textbf{30/198} & \textbf{124/198} & \textbf{196/198} & \textbf{173/198 (87.4\%)} \\
\hline
\end{tabular}
\end{table}

\begin{figure}[t]
    \centering
    \includegraphics[width=\linewidth]{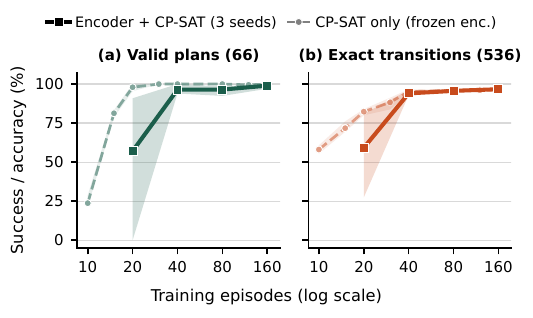}
    \vspace{-1.5em}
    \caption{\textbf{Data efficiency across training episodes.}
    (a)~Valid plans found on the $66$ test tasks ($4$--$6$ objects) and
    (b)~exact next-state transition accuracy on $536$ held-out transitions
    as a function of $3$-object training episodes.}
    \vspace{-1.5em}
    \label{fig:data_efficiency}
\end{figure}

\paragraph{Generalization and end-to-end execution.}
\autoref{tab:e2e_results} evaluates zero-shot transfer across all three
seeds ($198$ tasks). Full BFS finds a valid plan on $196/198$ ($99.0\%$) tasks. In the $2$ unsolved \emph{Affordance Swap} tasks (seed~1), the encoder assigns the cracker box different invariant codes in the start and goal images, so the goal is unreachable. Every plan on \emph{Affordance Swap} and \emph{Pocket Trap} ($142/142$) matches the shortest oracle plan length ($4$--$6$ steps) in under $9$\,ms median search time.

To show that these tasks require multi-step planning rather than simple
heuristics, we test two restricted search baselines on the exact same
learned models. \emph{Greedy} search moves one object to its goal at a
time and fails on all swaps and pocket traps ($30/198$ overall).
\emph{Monotonic} BFS forbids moving any object already at its goal, so
it solves swaps but fails completely on \emph{Pocket Trap} ($0/72$).
Full BFS solves $72/72$ \emph{Pocket Trap} tasks (\autoref{fig:intro}),
showing that the learned operators capture the pick-and-push coupling
needed to undo and restore satisfied goals.

Executing the Full BFS plans open loop in MuJoCo reaches the 
goal on $173/198$ ($87.4\%$) rollouts, including $44/48$ ($91.7\%$) on
the hardest $6$-object layouts. All $23$ physical misses on valid plans
come from low-level execution errors (stopped pushes or failed grasps)
rather than symbolic or perception errors.

\paragraph{Data efficiency.}
\autoref{fig:data_efficiency} shows how planning success and model
accuracy scale with the number of $3$-object training episodes. With all $160$ episodes, the full
pipeline reaches $96.7\%$ exact transition accuracy and $99.0\%$ valid
plans. Even with just $40$ episodes (a quarter of the data), retraining
both the encoder and CP-SAT from scratch already achieves $94.0\%$ exact
transition accuracy and $96.5\%$ valid plans across seeds.

Below $40$ episodes, the two curves in \autoref{fig:data_efficiency}
diverge: at $20$ episodes, retraining the full pipeline from scratch
drops sharply with high variance across seeds, whereas fitting CP-SAT
alone on a fixed $160$-episode encoder still solves $98.0\%$ of the test
tasks. In other words, most of the training data is needed to learn
reliable visual object codes rather than the symbolic rules themselves.

\section{Conclusion}
\label{sec:conclusion}

We presented a framework for learning first-order world models directly from
RGB-D transitions and opaque skill IDs. Preliminary results show that a model
trained on $3$-object scenes generalizes zero-shot to unseen $4$--$6$ object
rearrangements with both prehensile and non-prehensile skills.

\bibliographystyle{plainnat}
\bibliography{references}

\end{document}